%% file: main.tex
\documentclass[10pt,twocolumn,letterpaper]{article}

\usepackage{wacv}      

\usepackage{multirow}
\input{preamble}

\definecolor{wacvblue}{rgb}{0.21,0.49,0.74}
\usepackage[pagebackref,breaklinks,colorlinks,allcolors=wacvblue]{hyperref}

\def\wacvPaperID{2406} 
\def\confName{WACV}
\def\confYear{2027}

\input{z-macros}

\title{SPAR-GS: Semantic Prior-Guided Representation Allocation for Satellite Gaussian Splatting}

\author{
Devjyoti Chakraborty$^{1}$ \quad
Rakandhiya D. Rachmanto$^{1}$ \quad
Zaki Sukma$^{1}$ \quad
In Kee Kim$^{1}$ \\
Suchendra M. Bhandarkar$^{1}$ \quad
Lakshmish Ramaswamy$^{1}$ \quad
Deepak R. Mishra$^{2}$ \quad
Nancy K. O'Hare$^{2}$\\
School of Computing$^{1}$ \quad Department of Geography$^{2}$\\
University of Georgia\\
{\tt\small
{devjyoti.chakraborty}@uga.edu
}
}

\begin{document}
\maketitle

\input{sec/0_abstract}
\input{sec/1_intro}
\input{sec/1.x_related_works}

\input{sec/2_formatting}

\input{sec/3_experiments}

\input{sec/4_conclusion}

\section*{Acknowledgments}
This work was supported by the U.S. Army Research Laboratory (ARL) under Contract No. W911NF-24-20006. The views and conclusions contained in this document are those of the authors and should not be interpreted as representing the official policies, either expressed or implied, of ARL or the U.S. Government. The U.S. Government is authorized to reproduce and distribute reprints for Government purposes notwithstanding any copyright notation herein.

{
    \small
    \bibliographystyle{ieeenat_fullname}
    \bibliography{main}
}

\end{document}

%% file: preamble.tex
\usepackage{bbm}
\usepackage{algorithm}
\usepackage{algpseudocode}
\usepackage{arydshln}

%% file: z-macros.tex
\newcommand{\para}[1]{\vspace{1mm}\noindent{\bf #1.}}

\definecolor{fgray}{gray}{0.9}
\definecolor{auburn}{rgb}{0.43, 0.21, 0.1}
\definecolor{rblue}{rgb}{0.84, 1.0, 1.0}
\definecolor{ao}{rgb}{0.0, 0.0, 1.0}
\definecolor{navyblue}{rgb}{0.0, 0.0, 0.5}

\newcounter{ikkcounter}
\newcounter{tcounter}
\newcounter{Xcounter}  
\newcounter{Rcounter}

\newcommand{\sys}{SPAR-GS\xspace}

%% file: sec/0_abstract.tex
\begin{abstract}
Accurate digital surface models (DSMs) from satellite imagery support urban modeling, disaster assessment, and large-scale mapping. 
However, DSMs must be recovered from sparse multi-date images affected by shadows, vegetation, low texture, and illumination variation. 
Under these conditions, photometric supervision is ambiguous, making Gaussian initialization and adaptive refinement difficult. 

In this work, we present \sys, a semantic prior-guided Gaussian splatting framework for satellite DSM reconstruction. 
Rather than imposing uncertain semantic and monocular priors as geometric targets, \sys uses these priors to shape the Gaussian representation and leaves final geometry to multi-view evidence.
\sys is built on EOGS and learns semantic attributes within the shared Gaussian representation. It initializes Gaussians from a confidence-weighted pseudo-surface fused from multi-view Depth Anything V2 predictions. During optimization, persistent semantic boundaries determine where and how finely densification adds capacity.
Across seven DFC2019 and IARPA scenes, \sys reduces mean DSM MAE from 1.64m to 1.44m (11.8\%) over EOGS and improves every scene. 
Our ablation study confirms the contribution of each component, with refinement gains concentrated near semantic transitions, while using the same monocular prior as persistent geometric supervision degrades accuracy.
\end{abstract}

%% file: sec/1_intro.tex
\section{Introduction} \label{sec:introduction}

Satellite 3D reconstruction is widely used for urban modeling, geospatial monitoring, disaster assessment, and large-scale mapping ~\cite{kunwar2021dfc2019,mari2022satnerf,mari2023eonerf}.
In these settings, downstream decisions depend directly on the metric accuracy of the recovered digital surface model (DSM) ~\cite{kunwar2021dfc2019}. 
It must be reconstructed from only a small collection of multi-date optical images, and errors at building edges and ground–structure transitions propagate into volume estimation, change detection, and damage assessment ~\cite{mari2021stockpile,tian2016buildingchange,tian2015damage}.
Recovering accurate surface geometry from such sparse, heterogeneous observations is therefore both an application need and a technical challenge.

Prior work on satellite neural reconstruction has largely focused on the imaging challenges of this domain, \eg, sparse viewpoints, RPC cameras, transient content, and illumination variation, leaving open how uncertain priors should shape the representation itself ~\cite{derksen2021shadownerf,mari2022satnerf,mari2023eonerf,billouard2024satngp, chakraborty2025solar}. 
More recently, 3D Gaussian Splatting (3DGS) has provided an explicit and efficient alternative ~\cite{kerbl2023gaussians}. 
In particular, EOGS ~\cite{aira2025eogs} adapts it to Earth-observation imagery through affine cameras and geometric shadow modeling.

The central challenge is geometric {\em identifiability}. 
Satellite geometry must be inferred from relatively few, irregular observations affected by shadows, seasonal change, vegetation, low texture, and radiometric variation ~\cite{derksen2021shadownerf,mari2022satnerf,mari2023eonerf, chakraborty2026prescan}.
Different geometries can, therefore, explain the available images similarly well. 
For Gaussian representations, this ambiguity affects both initialization and adaptive refinement~\cite{kerbl2023gaussians,aira2025eogs}.
A finite initial primitive budget should be concentrated near plausible surfaces, yet inaccurate prior geometry can bias reconstruction if trusted too strongly. 
During optimization, conventional 3DGS densifies from positional-gradient statistics developed for densely observed, ground-level capture~\cite{kerbl2023gaussians,ye2024absgs,deng2025edc}.
Under Earth-observation conditions, these statistics also respond strongly to these same factors, so densification does not consistently track surface geometry, and capacity is spent away from roof edges, building–ground transitions, and other discontinuities that matter most for DSM accuracy.

Monocular depth and semantic information provide complementary structure, but
both are uncertain. Monocular depth captures coarse relative surface shape yet
suffers from scale ambiguity and spatially varying errors; semantic labels may
be noisy or misaligned, although their discontinuities often indicate changes
in geometry or visibility. Directly imposing either prior as geometry can
therefore replace photometric ambiguity with prior-induced bias. Our premise is
instead that \emph{uncertain priors should shape the representation without being imposed as explicit metric geometric targets}. We test this premise directly: the same monocular prior improves reconstruction as an initialization scaffold while degrading it as persistent supervision. Existing satellite methods primarily use
semantics as prediction or supervision~\cite{
wagner2025semantic,sun2025sparseSatellite}, while monocular depth is commonly introduced as
geometric supervision~\cite{huang2026skysplat,liu2025satdn}. Existing 3DGS
density-control methods, meanwhile, rely on photometric, geometric, or local
image-structure cues. These directions do not jointly address prior-guided
initialization and persistent semantic-boundary-guided refinement for metric
satellite DSM reconstruction.

We present \sys{}, a semantic prior-guided Gaussian splatting framework built
on EOGS. First, we augment the shared Gaussian representation with learnable
semantic attributes, confidence- and class-weighted supervision, and
semantic-opacity and entropy regularization. Second, Depth Anything
V2~\cite{yang2024depthanythingv2} provides relative surface proposals that are
placed metrically using calibrated camera altitude bounds, robustly fused
across views, and used for confidence-aware structured initialization.
Residual volumetric sampling preserves flexibility where this pseudo-surface is
missing or inaccurate. Third, repeated semantic-boundary observations are
accumulated at visible Gaussian centers and used to modulate
reconstruction-supported densification. The resulting evidence controls both
\emph{where} additional capacity is introduced and \emph{how finely} split
primitives are represented. The monocular pseudo-surface is discarded as a
geometric constraint after initialization, leaving the final surface to
multi-view optimization.

    Across four DFC2019 JAX scenes~\cite{kunwar2021dfc2019} and three IARPA
scenes, \sys{} improves the matched EOGS baseline on all seven AOIs, reducing
mean DSM MAE from $1.64\,\mathrm{m}$ to $1.44\,\mathrm{m}$ ($11.8\%$), while adding only about 35 s of runtime per scene.
Ablations show gains from semantic representation learning, structured
initialization, boundary-guided densification, and boundary-adaptive splitting.
Regional analysis further shows that refinement gains concentrate near semantic
transitions, while imposing the same monocular prior as persistent geometric
supervision can substantially degrade reconstruction
(Sec.~\ref{sec:negative_depth_ablations}).

Our contributions address {\em how uncertain priors can be used to allocate an explicit representation for metric satellite DSM reconstruction}. More specifically:
\begin{itemize}
    \item 
    A {\bf shared semantic Gaussian representation} for satellite DSM reconstruction that couples confidence- and class-weighted semantic supervision with semantic-opacity and entropy regularization within the same representation used for appearance and geometry.
   
    \item 
    A {\bf confidence-aware structured initialization} that fuses
    multi-view monocular surface proposals, metrically places them using
    calibrated camera altitude bounds rather than reference-DSM statistics,
    and retains volumetric coverage to avoid constraining the final surface.

    \item 
    A {\bf semantic-boundary-aware refinement strategy} that accumulates
    repeated boundary observations to guide both densification priority and
    split resolution.
\end{itemize}

%% file: sec/1.x_related_works.tex
\section{Related Work}
\label{sec:related_work}

\para{Satellite neural reconstruction}
Satellite NeRF methods adapt neural rendering to sparse, multi-date imagery,
specialized camera models, transient content, and illumination variation.
S-NeRF~\cite{derksen2021shadownerf}, Sat-NeRF~\cite{mari2022satnerf}, and
EO-NeRF~\cite{mari2023eonerf} establish this line of work, 
and empirical comparisons have examined the impact of solar-correction components on reconstruction quality and cost \cite{chakraborty2025solar},
while later methods
introduce additional geometric priors through stereo depth, planarity, or
monocular depth supervision~\cite{
zhang2023sparsesatnerf,
wagner2026satgeonerf,
liu2025satdn,
huang2026skysplat}.
Semantic satellite NeRFs further learn semantic fields from multi-date or
sparse imagery~\cite{wagner2025semantic,sun2025sparseSatellite}. These works show that external priors can benefit satellite reconstruction,
but typically use them as supervisory or geometric constraints. SPAR-GS
instead focuses on how uncertain semantic and monocular cues can guide the
\emph{allocation of an explicit Gaussian representation} for metric DSM
reconstruction, a setting where reference geometry is unavailable at inference and priors must therefore inform rather than constrain the final surface. Closest to our setting, GeoGS~\cite{kim2026geogs} anchors sparse-view
satellite Gaussians to a Depth Anything V2 prior through a patch-wise
correlation loss and uses DINOv3 features for shadow-aware appearance,
while Reed et al.~\cite{reed2026fusing} distill foundation-model features
into EOGS-based Gaussians through a rendered-feature loss. Both introduce
priors as additional optimization losses; SPAR-GS instead uses monocular
depth only to place the initial Gaussians and uses explicit class labels
to decide where and how finely capacity is added.


\para{Gaussian splatting and semantic priors} 
3DGS~\cite{kerbl2023gaussians} provides an explicit representation with efficient differentiable rendering and adaptive density control. EOGS~\cite{aira2025eogs} adapts 3DGS to Earth-observation imagery and forms the reconstruction backbone of our method, while EOGS++ ~\cite{bournez2026eogspp}, SkySplat~\cite{huang2026skysplat}, and ShadowGS~\cite{luo2026shadowgs} address camera refinement, sparse-view generalization, depth priors, and illumination modeling. Outside the satellite domain, Semantic-NeRF~\cite{zhi2021semanticnerf}, Semantic Gaussians~\cite{guo2024semanticgaussians}, and SemanticSplat~\cite{li2025semanticsplat} incorporate semantic attributes into neural or Gaussian scene representations, primarily for semantic prediction or scene understanding. In SPAR-GS, semantic attributes are learned within the same Gaussian
representation used for DSM reconstruction, providing class-aware
regularization. Separately, persistent boundaries projected from the
georeferenced semantic raster guide adaptive capacity allocation.

\begin{figure*}[t] 
    \centering 
        \includegraphics[width=0.95\textwidth]{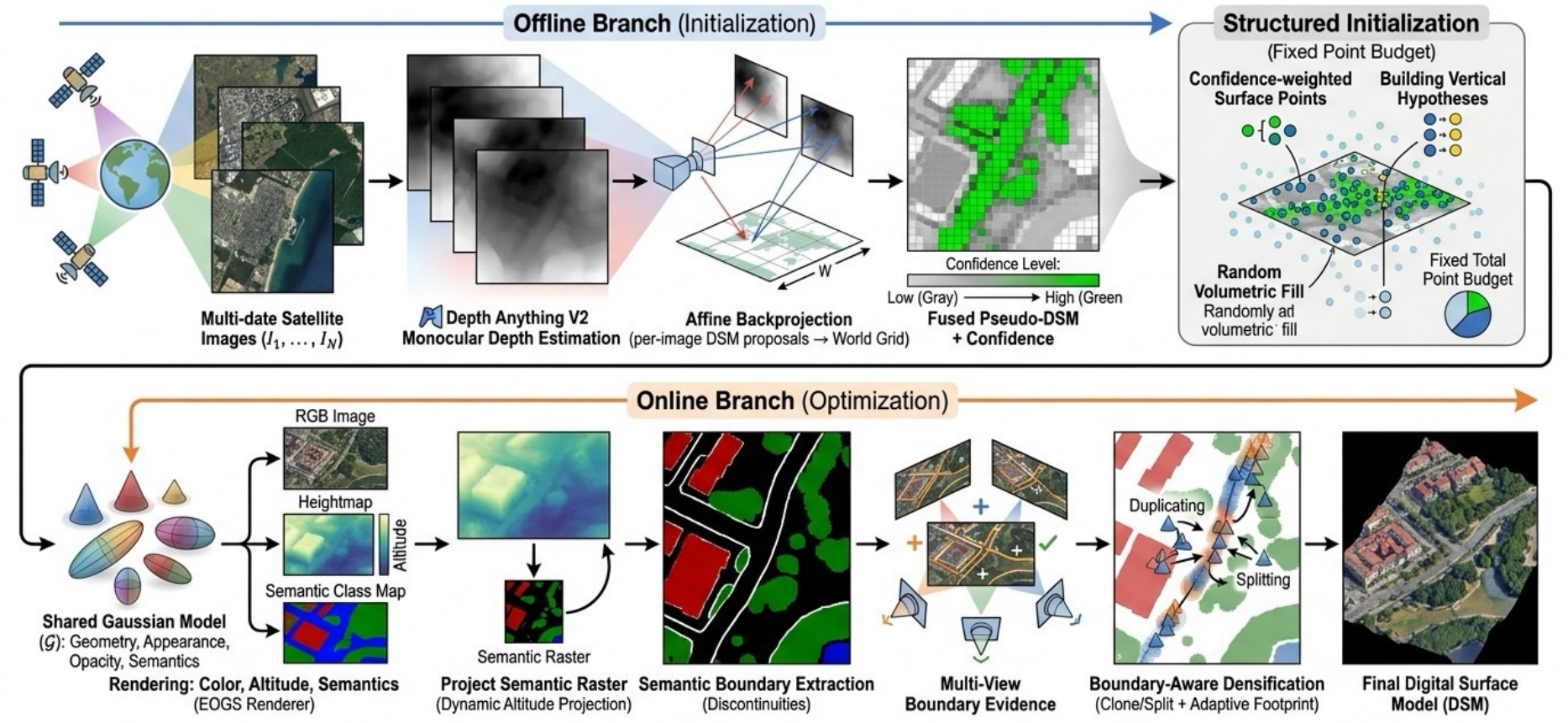} 
        \hrule\vspace{1.0mm}
        \caption{{\bf Overview of \sys{}.} {\em Monocular surface structure guides the initial Gaussian distribution, while persistent semantic boundaries guide where and how finely the representation is refined. Final geometry remains governed by multi-view reconstruction evidence.}} 
    \label{fig:method_overview} 
    \vspace{-2em}
\end{figure*}

\para{Density control and boundary-aware refinement}
Standard 3DGS densifies primitives using accumulated positional gradients
~\cite{kerbl2023gaussians}. AbsGS~\cite{ye2024absgs}, Efficient Density
Control~\cite{deng2025edc}, and structure-aware densification
~\cite{lyu2026structureaware} improve this process using alternative gradient
statistics, splitting and pruning strategies, or local image structure.
GradiSeg~\cite{li2024gradiseg} is the closest work to our adaptive-refinement
component: it targets 3D semantic segmentation and uses learned identity
gradients to improve Gaussian distributions near semantic boundaries.
SPAR-GS differs in both task and mechanism. We target metric satellite DSM
reconstruction and accumulate repeatedly projected georeferenced semantic
boundaries at visible Gaussians, using this evidence to modulate
reconstruction-supported densification and split resolution. Unlike approaches
that modify density control in isolation, this adaptive allocation operates
together with a prior-guided structured initialization: uncertain monocular
structure determines where part of the Gaussian budget begins, while persistent
semantic structure determines where and how finely additional capacity is
allocated. In both stages, the priors shape the representation without directly
prescribing metric surface geometry.

%% file: sec/2_formatting.tex
\section{Method}
\label{sec:method}

\subsection{Overview}
\label{sec:method_overview}

Given multi-date satellite images
$\{I_i,\mathcal{P}_i\}_{i=1}^{N}$ and a georeferenced semantic raster
$Y^{\mathrm{map}}$, our goal is to reconstruct a digital surface model (DSM)
over the area of interest. We build on EOGS~\cite{aira2025eogs} and introduce
three complementary mechanisms for incorporating uncertain structural priors.

First, learnable semantic attributes and semantic regularization provide a
shared Gaussian representation. Second, multi-view monocular surface
proposals are metrically placed and confidence-fused to structure the initial
Gaussian while retaining volumetric coverage. Third, persistent
semantic-boundary observations guide reconstruction-supported densification
priority and split resolution.

These mechanisms follow a common principle: uncertain priors should shape the
representation without being imposed as explicit metric geometric targets.
Monocular depth acts only as an initialization scaffold, semantic information
provides structural cues for refinement, and final geometry remains governed
by multi-view reconstruction.

\subsection{Shared Semantic Gaussian Representation}
\label{sec:semantic_representation}

We augment the original EOGS Gaussian representation with learnable semantic
logits $\mathbf{s}_k\in\mathbb{R}^{C}$ in addition to its appearance,
geometry, and opacity parameters. The corresponding per-Gaussian semantic distribution is:
\begin{equation}
\boldsymbol{\pi}_k
=
\operatorname{softmax}(\mathbf{s}_k).
\label{eq:semantic_probability}
\end{equation}
Semantic attributes remain part of the same shared Gaussian representation;
we do not construct independent class-specific Gaussian models.

Using the ordinary Gaussian visibility and alpha-compositing weights
$w_{ik}(\mathbf{u})$, the semantic score at pixel $\mathbf{u}$ is rendered as:
\begin{equation}
\widehat{\mathbf{Z}}_i(\mathbf{u})
=
\sum_k
w_{ik}(\mathbf{u})
\boldsymbol{\pi}_k .
\label{eq:semantic_render}
\end{equation}
Because the accumulated alpha mass need not equal one,
$\widehat{\mathbf{Z}}_i$ is treated as an opacity-composited semantic score
rather than an already normalized categorical distribution.

Semantic targets are obtained by projecting the georeferenced raster into the
current view using the rendered altitude and inverse affine camera, without
differentiating through the discrete lookup. We supervise the rendered semantic
field with confidence and class-weighted cross entropy
$\mathcal{L}_{\mathrm{sem}}$. Valid pixels are weighted by the rendered
initialization confidence, clipped to $[0.05,1]$, while building labels are
mildly emphasized and vegetation labels relaxed. The learned semantic field is
subsequently reused as a structural signal for reconstruction. Because the semantic scores use the same alpha-compositing weights as the
renderer, $\mathcal{L}_{\mathrm{sem}}$ can also provide gradients to Gaussian
parameters that affect visibility and opacity. 

We additionally introduce two per-Gaussian semantic regularizers. First, a
semantic-opacity prior:
\begin{equation}
\mathcal{L}_{\mathrm{opsem}}
=
\frac{1}{K}
\sum_{k=1}^{K}
\left[
\pi_{k,\mathrm{veg}}\,o_k
+
\pi_{k,\mathrm{bld}}\,(1-o_k)
\right],
\label{eq:semantic_opacity}
\end{equation}
discourages highly opaque vegetation primitives while encouraging building
primitives to maintain opacity. Second, semantic entropy regularization:
\begin{equation}
\mathcal{L}_{\mathrm{ent}}
=
-\frac{1}{K}
\sum_{k=1}^{K}
\sum_{c=1}^{C}
\pi_{k,c}
\log(\pi_{k,c}+\epsilon)
\label{eq:semantic_entropy}
\end{equation}
encourages confident per-Gaussian semantic identities. The confidence weight is the rendered, detached pseudo-surface fusion confidence, clipped to $[0.05,1]$; it weights semantic supervision but does not serve as a geometric target.

Thus, semantics are learned jointly within the Gaussian representation and
provide class-aware regularization during reconstruction, while projected
semantic-raster boundaries provide the structural cue used for adaptive
refinement.

\subsection{Prior-Guided Structured Initialization}
\label{sec:structured_initialization}

\para{Camera-scaled monocular pseudo-surface}
For each satellite image $I_i$, Depth Anything V2
(DAMV2)~\cite{yang2024depthanythingv2} provides a relative depth map $d_i$.
Since monocular depth is not intrinsically metric, we robustly normalize each
prediction using its $2$nd and $98$th percentiles:
\begin{equation}
\bar d_i(\mathbf{u})
=
\operatorname{clip}
\left(
\frac{
d_i(\mathbf{u})-q_{2}(d_i)
}{
q_{98}(d_i)-q_{2}(d_i)+\epsilon
},
0,1
\right).
\label{eq:depth_normalization}
\end{equation}
The relative prediction is placed in metric altitude coordinates using the
camera-derived envelope $[z_{\min},z_{\max}]$.
Let
\[
z_c=\frac{z_{\min}+z_{\max}}{2}.
\]
We map the normalized relative depth into the central fraction $\rho$ of this
interval:
\begin{equation}
H_i^{\mathrm{img}}(\mathbf{u})
=
z_c
+
\rho
\left(
\bar d_i(\mathbf{u})-\frac{1}{2}
\right)
(z_{\max}-z_{\min}),
\label{eq:camera_depth_scaling}
\end{equation}
using $\rho=0.5$ for all scenes to avoid forcing uncertain monocular
predictions to span the full camera altitude envelope. Thus, DAMV2 supplies relative surface
structure while calibrated camera geometry supplies the metric altitude
envelope; the reference DSM is not used to scale the monocular predictions.

Each altitude proposal is backprojected through the corresponding EOGS affine
camera and rasterized onto a common world grid. To prevent individual views
from dominating the fusion, each camera contributes at most one median
altitude per grid cell. We first reject cross-view altitude outliers using a robust MAD threshold. The fused pseudo-DSM is then:
\begin{equation}
D^{p}(\mathbf{x})
=
\operatorname{median}_{i\in\mathcal{V}_{\mathbf{x}}}
H_i^{\mathrm{world}}(\mathbf{x}),
\label{eq:pseudo_dsm_fusion}
\end{equation}
where $\mathcal{V}_{\mathbf{x}}$ denotes the inlier views after MAD-based
rejection of inconsistent altitude proposals. Let
$n(\mathbf{x})=|\mathcal{V}_{\mathbf{x}}|$ and
\[
M(\mathbf{x})=
\operatorname{median}_{i\in\mathcal{V}_{\mathbf{x}}}
\left|H_i^{\mathrm{world}}(\mathbf{x})-D^p(\mathbf{x})\right|
\]
denote the inlier support and residual disagreement. We define:
\begin{equation}
c^p(\mathbf{x})
=
\min\left(\frac{n(\mathbf{x})}{N_{\mathrm{tar}}},1\right)
\exp\left(-\frac{M(\mathbf{x})}{\tau_c}\right),
\label{eq:pseudo_dsm_confidence}
\end{equation}
with $N_{\mathrm{tar}}=5$ and $\tau_c=2\,\mathrm{m}$.
Interpolated cells are assigned zero confidence.

\para{Structured point allocation}
Only observed, non-interpolated cells with valid support and positive
confidence are eligible for pseudo-surface initialization. Sampling is
confidence-dominant, with local surface slope and semantic class providing
secondary preferences. A limited subset of building samples receives nearby
vertical hypotheses to accommodate uncertain roof levels.

The remaining budget is sampled uniformly in the scene volume, preserving
coverage where the pseudo-surface is missing or inaccurate. Thus, the
pseudo-DSM biases only the initial Gaussian placement and does not constrain
the final reconstructed altitude.

\subsection{Boundary-Aware Adaptive Allocation}
\label{sec:boundary_densification}

\paragraph{Repeated-observation boundary evidence.}
The projected semantic target introduced in
Sec.~\ref{sec:semantic_representation} also provides a structural signal for
density control. We extract semantic boundaries from valid horizontal and vertical
4-neighbour pixel pairs whose class labels differ, then dilate the result with
a $K_b\times K_b$ kernel to tolerate small label and projection
misalignments, producing $B_i$.

A boundary observed in only one view may result from occlusion,
misregistration, or label noise. We therefore accumulate evidence over
repeated training observations. For Gaussian $k$ at observation $t$, let
$\beta_{tk}$ denote the bilinearly sampled boundary value at its projected
center and let $v_{tk}\in\{0,1\}$ indicate that its center projects inside the valid
semantic region and the Gaussian is marked visible by the EOGS renderer. Its accumulated boundary score is:
\begin{equation}
b_k
=
\operatorname{clip}
\left(
\frac{
\sum_t v_{tk}\beta_{tk}
}{
\sum_t v_{tk}+\epsilon
},
0,1
\right).
\label{eq:boundary_score}
\end{equation}
Persistent semantic transitions therefore receive high scores, whereas
isolated or inconsistent observations have limited influence.

\para{Boundary-guided density control}
Standard Gaussian densification uses an accumulated positional-gradient
statistic $g_k$. SPAR-GS preserves this reconstruction signal and uses
semantic-boundary evidence only to modulate its priority:
\begin{equation}
p_k
=
g_k
\left(
1+\lambda_b b_k
\right),
\label{eq:boundary_priority}
\end{equation}
where $\lambda_b$ controls the strength of boundary guidance.
Densification candidates satisfy $p_k\geq\tau_g$ and are ranked according to
$p_k$ when the event budget is exceeded. Boundary evidence therefore promotes
weak but nonzero reconstruction gradients near persistent semantic transitions,
while remaining multiplicatively coupled to reconstruction evidence
($p_k=0$ whenever $g_k=0$).

Candidate Gaussians are cloned or split following the standard screen-space
criterion. For split Gaussians, boundary evidence additionally controls the
spatial footprint of the children. With $N_c$ children and minimum
boundary-scale factor $\eta_b\in(0,1]$, we define:
\begin{equation}
\phi_k
=
1-b_k(1-\eta_b),
\qquad
\boldsymbol{\sigma}_{k,j}^{\mathrm{new}}
=
\frac{\boldsymbol{\sigma}_k}{0.8N_c}
\phi_k .
\label{eq:boundary_child_scale}
\end{equation}
Interior Gaussians ($b_k\approx0$) retain the ordinary split scale, whereas
persistent boundary Gaussians produce finer children. 
The two operations are complementary:
Eq.~\eqref{eq:boundary_priority} determines \emph{where} additional capacity
is allocated, while Eq.~\eqref{eq:boundary_child_scale} determines
\emph{how finely} that capacity is represented.

To prevent uncontrolled growth, additions are capped at
$20{,}000$ Gaussians per densification event and the complete model is capped
at $1.45\times10^6$ primitives. Standard opacity and screen-space pruning
remain active after refinement.

\subsection{Training Objective and Details}
\label{sec:optimization}

The complete differentiable objective augments the EOGS
reconstruction objective with our three semantic terms:
\begin{equation}
\mathcal{L}
=
\mathcal{L}_{\mathrm{EOGS}}
+
\lambda_{\mathrm{sem}}
\mathcal{L}_{\mathrm{sem}}
+
\lambda_{\mathrm{opsem}}
\mathcal{L}_{\mathrm{opsem}}
+
\lambda_{\mathrm{ent}}
\mathcal{L}_{\mathrm{ent}}.
\label{eq:final_objective}
\end{equation}
All three semantic terms are activated after iteration $1000$ (of $5000$ total) with weight
$0.01$. Boundary-aware refinement is a discrete density-control step applied
after gradient computation and introduces no additional differentiable
geometric objective. The DAMV2 altitude proposals are used only for initialization and are not retained as geometric optimization targets. Their detached fusion confidence
is retained only to weight semantic supervision.

All experiments use $5{,}000$ iterations, with boundary-aware densification at
$1200$, $1600$, $2000$, $2400$, and $2800$. Boundary evidence is accumulated
over the preceding $25$ iterations and the current event. We use
$\lambda_b=7$, $K_b=9$, $\eta_b=0.60$, $\tau_g=10^{-5}$, minimum opacity
$0.001$, and screen-space split/pruning threshold $20$, fixed across scenes.

%% file: sec/3_experiments.tex
\begin{table*}[t]
    \centering
    \caption{{\bf DSM reconstruction accuracy in meters (lower is better).}
    {\em $\dagger$ denotes values reported by the corresponding published method;
    EOGS, EO-NeRF and \sys{} are evaluated under the matched protocol of Sec.~\ref{sec:experimental_setup}. Gains are measured relative to the matched
    EOGS baseline. Percentage improvements are computed from unrounded MAE values.
    Std. reports the standard deviation across runs.}}
    \label{tab:main_results}
    \resizebox{0.8\textwidth}{!}{
    \begin{tabular}{l:cc:cc:cc:cc}
        \toprule
        Scene
        & EOGS
        & Std. ($n=10$)
        & EO-NeRF
        & ShadowGS$^\dagger$
        & \sys{}
        & Std. ($n=10$)
        & Absolute Gain
        & Relative Gain \\
        \midrule

        JAX-004
        & $1.41$
        & $\pm 0.050$
        & $1.42$
        & $1.61$
        & $\mathbf{1.23}$
        & $\pm 0.034$
        & $0.18$
        & $12.8\%$ \\

        JAX-068
        & $1.10$
        & $\pm 0.049$
        & $1.22$
        & $0.98$
        & $\mathbf{0.89}$
        & $\pm 0.121$
        & $0.21$
        & $19.1\%$ \\

        JAX-214
        & $1.73$
        & $\pm 0.027$
        & $1.66$
        & $1.58$
        & $\mathbf{1.52}$
        & $\pm 0.031$
        & $0.21$
        & $12.1\%$ \\

        JAX-260
        & $1.55$
        & $\pm 0.041$
        & $1.69$
        & $1.32$
        & $\mathbf{1.30}$
        & $\pm 0.041$
        & $0.25$
        & $16.1\%$ \\

        \midrule

        IARPA-001
        & $1.58$
        & $\pm 0.033$
        & $2.07$
        & $1.44$
        & $\mathbf{1.43}$
        & $\pm 0.017$
        & $0.15$
        & $9.5\%$ \\

        IARPA-002
        & $1.99$
        & $\pm 0.015$
        & $2.41$
        & $\mathbf{1.85}$
        & $\mathbf{1.85}$
        & $\pm 0.012$
        & $0.14$
        & $7.0\%$ \\

        IARPA-003
        & $2.10$
        & $\pm 0.078$
        & $2.00$
        & $\mathbf{1.52}$
        & $1.89$
        & $\pm 0.034$
        & $0.21$
        & $10.0\%$ \\

        \midrule

        Mean
        & $1.64$
        & $--$
        & $1.78$
        & $1.47$
        & $\mathbf{1.44}$
        & $--$
        & $0.19$
        & $11.8\%$ \\

        \bottomrule
    \end{tabular}}
\end{table*}

\section{Experiments}
\label{sec:experiments}

\subsection{Experimental Setup} \label{sec:experimental_setup} We evaluate \sys{} on seven satellite AOIs: four DFC2019 Jacksonville scenes~\cite{kunwar2021dfc2019} (JAX-004, JAX-068, JAX-214, JAX-260) and three IARPA scenes (IARPA-001, IARPA-002, IARPA-003). Each contains multi-date pan-sharpened imagery, camera metadata, a
georeferenced semantic raster, and a reference DSM used only for evaluation.
The DFC2019 rasters are the US3D labels~\cite{bosch2019semantic},
derived automatically from HSIP airborne-LiDAR products and known to
contain substantial label noise~\cite{wagner2025semantic}; we therefore
treat them as an uncertain prior. Because the reference DSM comes from
the same LiDAR program, labels and evaluation geometry share an upstream
source, although only class identities, not heights, enter SPAR-GS. Operationally, SPAR-GS needs only a coarse georeferenced class map, which could be obtained from public building-footprint or land-cover products or from segmentation of the input imagery; we leave evaluating such sources to future work. Following EOGS~\cite{aira2025eogs}, RPC cameras are locally approximated by affine cameras and each scene is reconstructed independently. EOGS is our principal matched baseline, using the same imagery, camera models, scene bounds, optimization length, and DSM evaluation protocol as \sys{}. EO-NeRF~\cite{mari2023eonerf} results are also included as per evaluation protocol while ShadowGS~\cite{luo2026shadowgs} results are included  for contextual comparison. For component analysis on the four JAX scenes, we cumulatively add our semantic Gaussian representation and losses (\emph{Semantic}), structured initialization (\emph{+ Init.}), semantic-boundary densification priority (\emph{+ Boundary}), and boundary-dependent split scaling to obtain the full \sys{} model. This isolates semantic representation learning, structured initialization, boundary-guided densification, and boundary-adaptive splitting. All EOGS-based models are optimized for $5{,}000$ iterations with fixed boundary parameters (Sec.~\ref{sec:method}). We report DSM MAE in meters using the same ROI, raster resolution, valid-pixel mask, and vertical-alignment protocol as EOGS.


\subsection{DSM Reconstruction Accuracy}
\label{sec:main_results}

Table~\ref{tab:main_results} reports the main seven-scene comparison.
\sys{} improves the matched EOGS baseline on every evaluated AOI, reducing
mean DSM MAE from $1.64$\,m to $1.44$\,m, corresponding to an $11.8\%$
relative improvement.

The improvement is consistent across both datasets. On the three IARPA scenes,
mean MAE decreases from $1.89$\,m to $1.72$\,m ($8.8\%$). At the scene level,
the largest absolute reduction is $0.25$\,m on JAX-260, while JAX-068 shows
the largest relative reduction at $19.1\%$.

Our matched EOGS runs reproduce the published EOGS results~\cite{aira2025eogs}
within 0.04\,m on six of seven scenes. On IARPA-003, however, we obtain
2.10\,m versus the published 1.27\,m, which ShadowGS also reports as its
baseline. SPAR-GS is built on this EOGS run and inherits the offset, while
still reducing its error to 1.89\,m. Published ShadowGS values are therefore
approximately comparable to ours on the remaining six scenes, where SPAR-GS
matches or surpasses them, but not on IARPA-003.

\begin{table}[t]
    \centering
    \caption{{\bf Cumulative component ablation on the four DFC2019 JAX scenes.}
    {\em Values are DSM MAE in meters; lower is better. Each row adds one component
    to the preceding configuration.}}
    \label{tab:component_ablation}
    \resizebox{\columnwidth}{!}{
    \begin{tabular}{lccccc}
        \toprule
        Configuration
        & JAX-004
        & *-068
        & *-214
        & *-260
        & Mean \\
        \midrule

        EOGS
        & $1.41$
        & $1.10$
        & $1.73$
        & $1.55$
        & $1.45$ \\

        $+$ Sem. represent.
        & $1.33$
        & $0.99$
        & $1.67$
        & $1.52$
        & $1.38$ \\

        $+$ Str. initialization
        & $1.33$
        & $0.93$
        & $1.68$
        & $1.41$
        & $1.34$ \\

        $+$ Bnd-guided prio.
        & $1.27$
        & $0.91$
        & $1.57$
        & $1.38$
        & $1.28$ \\

        \shortstack[l]{
            $+$ Bnd-adaptive split. \\
            (\textbf{SPAR-GS})
        }
        & $\mathbf{1.23}$
        & $\mathbf{0.89}$
        & $\mathbf{1.52}$
        & $\mathbf{1.30}$
        & $\mathbf{1.24}$ \\

        \bottomrule
    \end{tabular}}
\end{table}

\subsection{Component Ablation}
\label{sec:component_ablation}

\begin{figure*}[!t]
    \centering

    \begin{subfigure}[t]{0.48\textwidth}
        \centering
        \includegraphics[width=\linewidth]
        {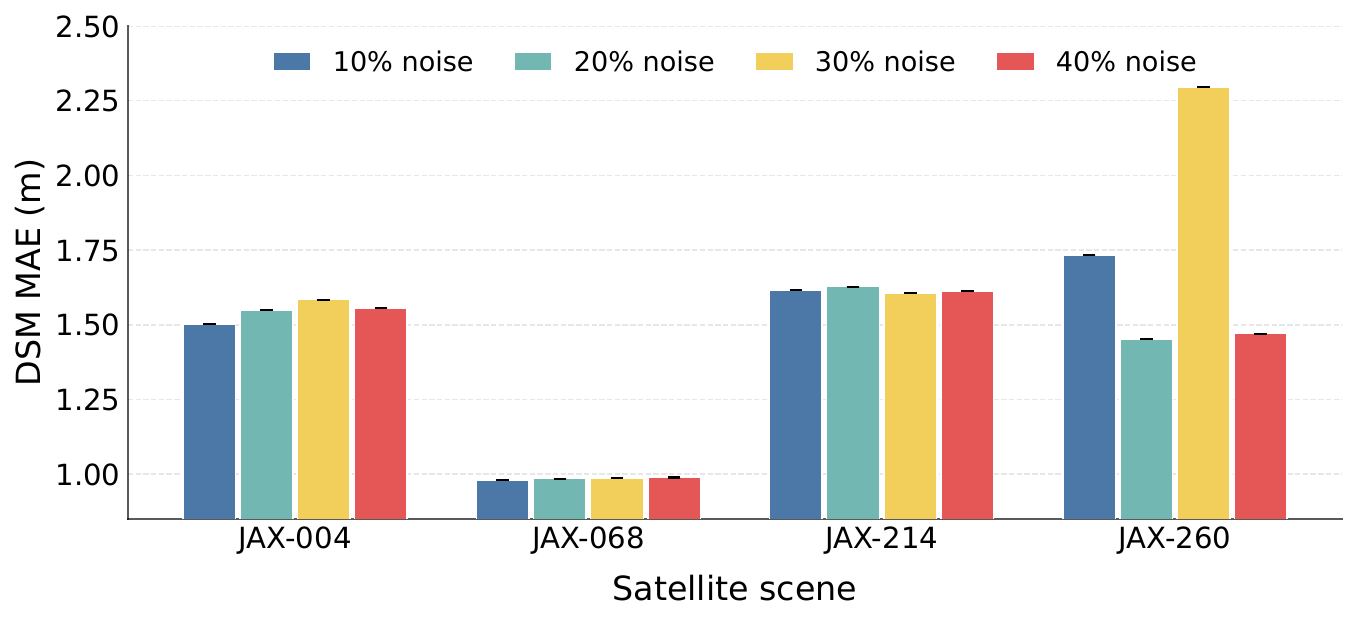}
        \caption{Random semantic corruption.}
        \label{fig:semantic_noise_random}
    \end{subfigure}
    \hfill
    \begin{subfigure}[t]{0.48\textwidth}
        \centering
        \includegraphics[width=\linewidth]
        {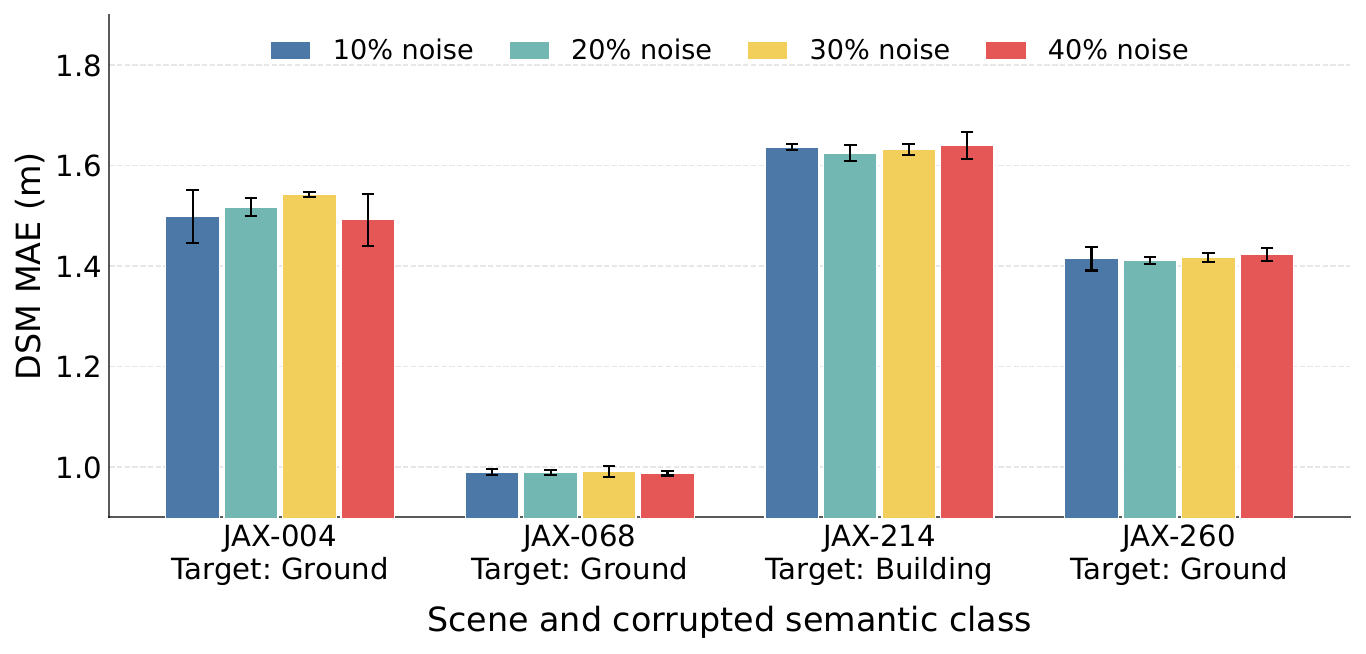}
        \caption{Targeted dominant-class corruption.}
        \label{fig:semantic_noise_targeted}
    \end{subfigure}
    \vspace{1mm}\hrule\vspace{-3.0mm}
    \caption{{\bf Sensitivity of \sys{} to semantic-label corruption.}
    {\em Random corruption is evaluated as a screening experiment, while targeted
    conditions are averaged over three runs with standard-deviation error
    bars. Lower DSM MAE is better.}}
    \label{fig:semantic_noise}
    \vspace{-1em}
\end{figure*}

We next decompose \sys{} into its principal components on the four DFC2019
JAX scenes. Each row of Table~\ref{tab:component_ablation} cumulatively adds
one component to the preceding configuration, allowing the effects of our semantic
representation learning, structured initialization, boundary-guided
densification priority, and boundary-adaptive splitting to be examined
separately.

Augmenting EOGS with our semantic representation and losses reduces mean MAE
from $1.45$\,m to $1.38$\,m. Structured initialization further lowers it
to $1.34$\,m, boundary-guided densification to $1.28$\,m, and
boundary-adaptive splitting to $1.24$\,m. Overall, \sys{} improves EOGS by $0.21\,\mathrm{m}$ ($14.7\%$), with the mean error decreasing at every stage of the cumulative ablation. 

\subsection{Boundary-Region Analysis} \label{sec:regional_analysis}
To isolate boundary-aware splitting, we hold the semantic representation,
structured initialization, boundary-guided priority, training schedule, and pruning fixed and enable only boundary-dependent split scaling. Relative to this matched control at
$1.28\,\mathrm{m}$ unmasked MAE, adaptive splitting reduces error by
$0.037\,\mathrm{m}$. To test whether it improves the regions it explicitly
targets, we partition the valid DSM region into pixels near semantic
transitions and the remaining interior.

\begin{table}[t] 
    \centering 
    \caption{{\bf Regional $\Delta$MAE from boundary-aware refinement (10 runs).} {\em Negative values denote improvement over the matched control; standard deviation is computed over run-wise changes.}} 
    \label{tab:boundary_region_results} 
    \resizebox{\columnwidth}{!}
    { 
        \begin{tabular}{lcccc} 
            \toprule 
            Evaluation 
                & \begin{tabular}[c]{@{}c@{}}Boundary\\ $\Delta$MAE\end{tabular}  
                & \begin{tabular}[c]{@{}c@{}}Std\\ ($\mathrm{m}$)\end{tabular}  & \begin{tabular}[c]{@{}c@{}}Interior\\ $\Delta$MAE\end{tabular} 
                & \begin{tabular}[c]{@{}c@{}}Std\\ ($\mathrm{m}$)\end{tabular} \\ 
            \midrule 
            Unmasked & $\mathbf{-0.0487}$\,m & $0.0042$ & $-0.0289$\,m & $0.0050$ \\ 
            Masked & $\mathbf{-0.0319}$\,m & $0.0032$ & $+0.0018$\,m & $0.0016$ \\ 
            \bottomrule 
        \end{tabular} 
    } 
\end{table}

Table~\ref{tab:boundary_region_results} reports MAE changes relative to the control using a nine-pixel boundary dilation. 
We observe that refinement tends to yield larger gains near semantic transitions: boundary-region MAE improves by $0.0487$\,m versus $0.0289$\,m in the unmasked interior, while under masked evaluation it improves by $0.0319$\,m and the interior remains effectively unchanged ($+0.0018$\,m). The measured improvement increases as the evaluated boundary neighborhood is
expanded, from $0.0245$\,m at three pixels to $0.0365$\,m at five and
$0.0487$\,m at nine pixels. This indicates that the benefit extends beyond the
immediate semantic contour into the broader neighborhood targeted by the
dilated boundary mechanism, while remaining larger than in the remaining
interior.

\para{Edge-source control} 
Replacing the semantic-boundary
evidence $b_k$ in Eq.~\eqref{eq:boundary_priority} with Canny image edges,
holding all else fixed, raises mean MAE on the four JAX scenes from
$1.28\,\mathrm{m}$ to $1.77\,\mathrm{m}$, worse than the EOGS baseline
itself ($1.45\,\mathrm{m}$). Generic image edges respond to pavement markings, shadow
boundaries, and texture, so evidence accumulates in photometrically busy
but geometrically flat regions; these responses are persistent across
views and are therefore not suppressed by Eq.~\eqref{eq:boundary_score}.
The gain thus depends on semantic transitions rather than generic image
structure.

\para{Capacity control}
The improvement is also not explained by simply retaining a larger Gaussian
population. Removing screen-space pruning increases the mean final population
from approximately $86{,}760$ to $105{,}419$ Gaussians, yet worsens unmasked
MAE from $1.24\,\mathrm{m}$ to $1.30$\,m. Increased representation size alone
therefore does not reproduce the gain obtained through boundary-guided
allocation.

\begin{figure*}[t]
    \centering
    \includegraphics[width=0.95\textwidth]{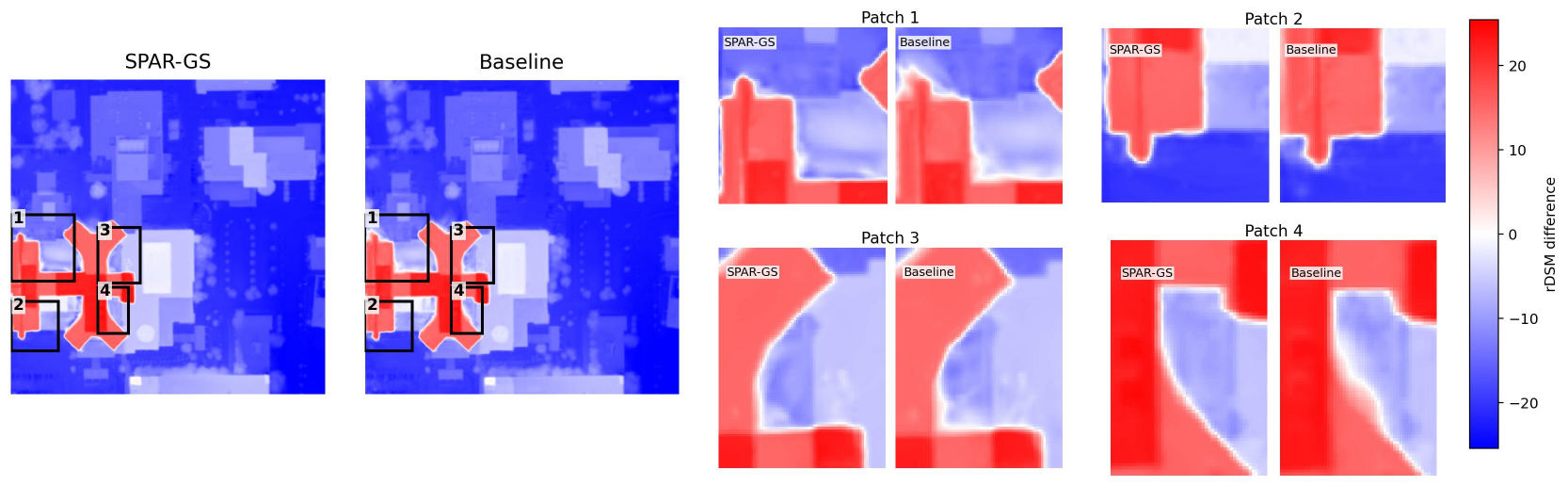}
    \vspace{1mm}
    \includegraphics[width=0.95\textwidth]{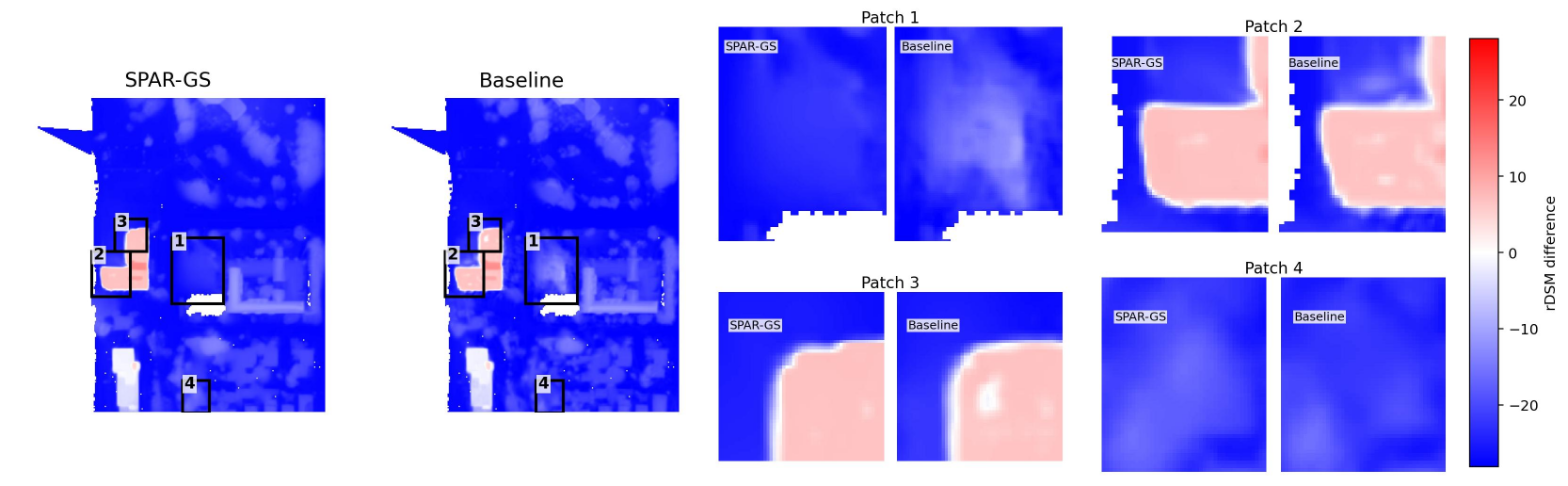}
    \hrule\vspace{1mm}
    \caption{{\bf Qualitative DSM comparison on JAX-068 (top) and JAX-260 (bottom).}
    {\em Compared with EOGS (Baseline), \sys{} produces cleaner surfaces with fewer reconstruction
    artifacts. Highlighted regions show tighter structural transitions and reduced
    artifacts near boundaries, consistent with the boundary-region analysis.}}
    \label{fig:qualitative_dsm}
\end{figure*}
\subsection{Priors as scaffolds vs. targets} \label{sec:negative_depth_ablations} 
We next examine why the monocular pseudo-surface is used only for structured initialization rather than retained as geometric supervision. We test three progressively weaker constraints: direct expected altitude, centered local shape, and self-stopping planarity.
\begin{table}[t]
    \centering
    \caption{{\bf Direct monocular-prior ablations.} {\em Positive $\Delta$MAE indicate
    worse reconstruction relative to matched controls.}}
    \label{tab:negative_depth_ablations}
    \small
    \resizebox{0.9\columnwidth}{!}{
    \begin{tabular}{lcc}
        \toprule
        Strategy 
            & \begin{tabular}[c]{@{}c@{}}$\Delta$ unmasked\\MAE\end{tabular}   
            & \begin{tabular}[c]{@{}c@{}}$\Delta$ masked\\MAE\end{tabular}  \\
        \midrule
        Direct expected altitude & $+0.2085$\,m & $+0.2489$\,m \\
        Centered local shape & $+0.0173$\,m & $+0.0227$\,m \\
        Self-stopping planarity & $+0.0041$\,m & $+0.0051$\,m \\
        \bottomrule
    \end{tabular}}
\end{table}

Table~\ref{tab:negative_depth_ablations} reports mean MAE changes relative to
matched controls. Direct altitude supervision is strongly detrimental, while removing absolute altitude and progressively weakening the constraint substantially reduces the degradation but does not produce a mean improvement. These results indicate that persistent monocular geometric supervision can bias reconstruction toward inaccurate prior structure. \sys{} therefore uses the pseudo-surface only to structure the initial Gaussian distribution, leaving subsequent multi-view optimization free to correct it.

\subsection{Robustness to Semantic Noise} \label{sec:semantic_noise} We evaluate sensitivity to imperfect semantic priors using random and targeted label corruption at rates of $10\%$, $20\%$, $30\%$, and $40\%$. Random corruption replaces selected valid labels with another valid class, while targeted corruption affects only the dominant non-background, non-\emph{other} class. Figure~\ref{fig:semantic_noise} shows that DSM error does not degrade monotonically with corruption rate and varies substantially by scene. JAX-068 and JAX-214 remain comparatively stable, whereas JAX-004 is more sensitive and JAX-260 shows larger variation under random corruption. This behavior is consistent with how \sys{} uses semantics: equal pixel-level corruption rates can affect boundary structure very differently, depending on whether errors preserve, remove, or introduce semantic transitions. Since semantic information influences initialization and boundary-guided refinement, the spatial placement of errors can matter more than their raw frequency. We therefore interpret these results as evidence of tolerance to imperfect semantic priors rather than monotonic robustness to increasing label noise.

\subsection{Qualitative DSM Analysis}
\label{sec:qualitative_results}
Figure~\ref{fig:qualitative_dsm} qualitatively compares EOGS and \sys{} on
JAX-068 and JAX-260. Across both scenes, \sys{} produces cleaner DSM surfaces
with fewer reconstruction artifacts and better-preserved local structure. The
highlighted regions further show sharper roof--ground transitions and reduced
boundary artifacts compared with EOGS, consistent with the regional analysis
in Sec.~\ref{sec:regional_analysis}, which shows that the refinement produces larger improvements within the semantic-boundary
neighborhood targeted by the mechanism than in the remaining interior. Due to
space constraints, we show only these two representative scenes; the same
overall trend of reduced artifacts and tighter structural transitions was
observed across the other scenes.

\para{Computational overhead}
On the same hardware, EOGS requires approximately $5{:}00$ min per scene,
while the complete \sys{} pipeline, including DAMV2 pseudo-surface generation,
requires $5{:}35$ min on average, corresponding to an $11.7\%$ end-to-end
runtime overhead. During Gaussian optimization, average GPU memory increases
from $2414$\,MB for EOGS to $2675$\,MB for \sys{} ($10.8\%$). 
Thus, the additional semantic and prior-guided components add limited runtime and memory cost, keeping SPAR-GS deployable in the operational settings of EOGS.

%% file: sec/4_conclusion.tex
\section{Conclusion} \label{sec:conclusion} 

We presented \sys{}, a semantic prior-guided Gaussian splatting framework for satellite DSM reconstruction. 
Building on EOGS, it combines a shared semantic Gaussian representation, confidence-aware structured initialization from multi-view monocular surface proposals, and semantic-boundary-aware refinement of densification priority and split resolution. 
These components follow a common principle: {\em uncertain priors should shape the representation without becoming hard geometric targets}. 
Across seven satellite scenes, 
\sys{} improves the matched EOGS baseline on every scene, reducing mean DSM MAE from $1.64$\,m to $1.44$\,m with gains concentrated near the semantic transitions the method targets.

\para{Future work}
\sys{} currently relies on an external georeferenced semantic raster and monocular depth estimates, making performance dependent on the quality and spatial relevance of these priors. 
We will therefore consider learned uncertainty, scene-adaptive initialization and refinement, and semantic cues without external raster supervision. 
More broadly, our results suggest that imperfect external priors can be useful for structuring and refining explicit 3D representations while leaving final geometric authority to multi-view image evidence.